\pdfoutput=1
\documentclass[12pt,a4paper]{article}
\usepackage[utf8]{inputenc}
\usepackage[margin=1in]{geometry}
\usepackage{amsmath,amssymb}
\usepackage{titlesec}
\usepackage{booktabs}
\usepackage{microtype}
\usepackage{hyperref}
\usepackage{graphicx}

\hypersetup{
    colorlinks=true,
    linkcolor=blue,
    filecolor=magenta,      
    urlcolor=cyan,
    pdftitle={Simon’s Principle and the Sustainability
of Automated Proof-Solving},
    pdfpagemode=FullScreen,
}

\titleformat{\section}{\large\bfseries}{\thesection}{1em}{}

\title{\textbf{Simon's Principle and the Sustainability of Automated Proof-Solving}}
\author{
  \textbf{Richard DeMillo}\\
  \small Georgia Institute of Technology
}

\usepackage{fancyhdr}
\begin{document}

\maketitle
\thispagestyle{fancy}
\begin{quote}
\small
\textit{``It is not enough to know how much it costs
to produce and transmit information; we must also know how much it
costs, in terms of scarce attention, to receive it."}\\[0.5ex]
\\
\raggedleft--- \textsc{Herbert Simon}, \textit{Designing organizations for an Information-Rich World} (1971)
\end{quote}
\vspace{1.5em}

\begin{abstract}
This paper presents a model of the structural failure of the automated proof-solving market. We show that automated proof production consumes human intellectual capacity not only by producing new proofs faster than they can be examined, but also by eroding the accumulated semantic agreements that make human review tractable in the first place.


\noindent\textbf{2020 ACM CCS:} Computing methodologies $\rightarrow$ Artificial intelligence; Theory of computation $\rightarrow$ Automated reasoning.

\end{abstract}

\vspace{1.5em}

\section{Introduction}
Fifty years ago, in a debate foreshadowing current controversies about AI mechanization of proof,  a widely circulated critique of formal methods in software development argued that mathematical knowledge has never been adequately characterized by the accumulation of proved theorems.\cite{demillo1979social} Rather, it was argued, what mathematicians regard as \textit{proof} is the product of overlapping dialogs, demonstrations, and refutations in which mathematical ideas and claims are examined, challenged, refined, and applied (often in unanticipated ways). 

In 1977, it was not fully appreciated that these dialogs consume a scarce resource: mathematicians' intellectual capacity. Producing proofs and assimilating them into mathematical knowledge draw on the same intellectual resources. Automated proof generation disrupts those relationships and the processes they enable.  In a previous paper \cite{demillo2026proofsolving}, we extended the decades-long debate over the role of radical reductionism in software engineering, arguing that---absent a robust social process involving human review---the rapid rise in formal Lean-verified proofs threatened to flood mathematical knowledge with unread (and likely unreadable) proof objects that similarly fail to function as what mathematicians commonly regard as valid proofs. Let us call the underlying epistemic principle, first articulated in \cite{demillo1979social}, the \textit{DLP Framework} 

The idea that prolific proof production changes an economic ecosystem in this way follows directly from Herbert Simon's observation---which I call \textit{Simon's Principle}---that a wealth of information creates a poverty of attention \cite{simon1971attention}. Simon recognized that the industrial production of information changes the scarce resource in an information economy from information to the capacity to consume it.

This paper examines the structural limits of knowledge production ecosystems in which the capacity to generate proofs grows independently of the capacity to assimilate them and suggests that, whatever near-term effect Lean-verified proofs have on the practice of mathematics, there is no sustainable market for automated proof production and consumption. A natural conclusion might be drawn that, contrary to popular speculation about a coming mathpocalypse\footnote{Colloquial portmanteau (also seen as \emph{mathocalypse} or \emph{mathapocalypse}) used in recent coverage and commentary to describe AI-driven proof-generation waves and ``end of math'' speculation; see, e.g., Jennifer Chu, ``Following the `mathocalypse,' mathematicians consider the future,'' \emph{MIT News}, November~20, 2026~\cite{chu2026mathocalypse}}. AI-based proof production is at best yet another productivity-enhancing digital innovation, not a replacement for human labor.
 
\section{A Structural Impossibility Result}

Let $N$ be the number of mathematical artifacts produced during some interval, and let $h_i$ represent the minimum amount of human effort necessary to assess the mathematical value of artifact $i$. If $H$ is the total human assessment capacity during the interval, then effort exceeds capacity whenever
\begin{equation}\label{eq:capacity}
  \sum_{i=1}^{N} h_i > H
\end{equation}
If for all $i$, $h_i \ge h_{min} >0$, then assessment is not sustainable because it exhausts available intellectual resources whenever
\begin{equation}\label{eq:bound}
  N>\frac{H}{h_{min}}
\end{equation}.

No assumptions about honesty, motivation, reviewer diligence, or the soundness of Lean-verification are necessary.  If $h_{min}>0$, then the impossibility hinges on what cannot be eliminated from  $h_i$ through automation, abstraction, sampling, or collective assessment, since formal certification does not discharge those remaining dimensions of assessment\cite{demillo2026proofsolving}.

In economic terms, Equation (\ref{eq:bound}) defines a class of institutional failures in which the industrial production of artifacts (goods) exceeds the structural capacity of the institution (buyers) charged with assessing their aggregate value. However, the theoretical model conflates the intellectual effort \textit{required} to assess a proof with the intellectual effort \textit{actually expended} on it. Value assessment depends upon human verification, and the existence of a verifiable artifact is not evidence of verification. As illustrated in Figure \ref{fig:dist-effort}, unbounded growth in proof production, juxtaposed with bounded or slowly growing human assessment capacity, suggests a rapidly growing concentration of probability mass at zero.\footnote{Bounded only by the availability of compute capacity} The shape of the distribution of actual verification effort is determined empirically by \textit{attention}\cite{demillo2026proofsolving}.  

Let $\hat{h}_i$ represent the observed human effort expended to assess proof $i$. We can assume that a successful assessment of proof $i$ requires that some human individual or institution undertakes an examination of the proof---thus expending human effort\footnote{We do not need to specify what form such an examination takes, except that it must at least involve reading the proof and assessing that the proof is adequate.}\textsuperscript{,}\footnote{We do not need to specify exactly what adequacy means, except that it should be a measure of the proof's value. For example, a proof may be judged adequate if a human reader concludes it is valid.  On the other hand, a reviewer---having undertaken an examination---may refute the proof by finding counterexamples and thereby replace an invalid proof of statement $X$ with a valid proof of $\neg X$} Thus, the probability that a randomly drawn proof is sufficiently valuable is given by

\begin{equation}\label{eq:2-stage}
  \Pr(\text{value}) = \Pr(\hat{h}_i > 0) \times \Pr(\text{adequate assessment} \mid \hat{h}_i > 0)
\end{equation}
\section{A Two-Stage Model}
Equation (\ref{eq:2-stage}) is essentially the behavioral versus structural decomposition used to bound the likelihood of detecting hacked ballots\cite{demillo2028sovcode} in certain types of voting machines \cite{bmd_secure}. As in any similar verification problem, two distinct questions arise:
\begin{description}
    \item[Structural:] What upper bound does finite human attention impose on the proportion of artifacts that can be meaningfully examined?
    \item[Empirical:]  How is human attention span actually distributed among the artifacts? 
\end{description}
\begin{figure} [ht]
    \centering
    \includegraphics[width=0.75\linewidth]{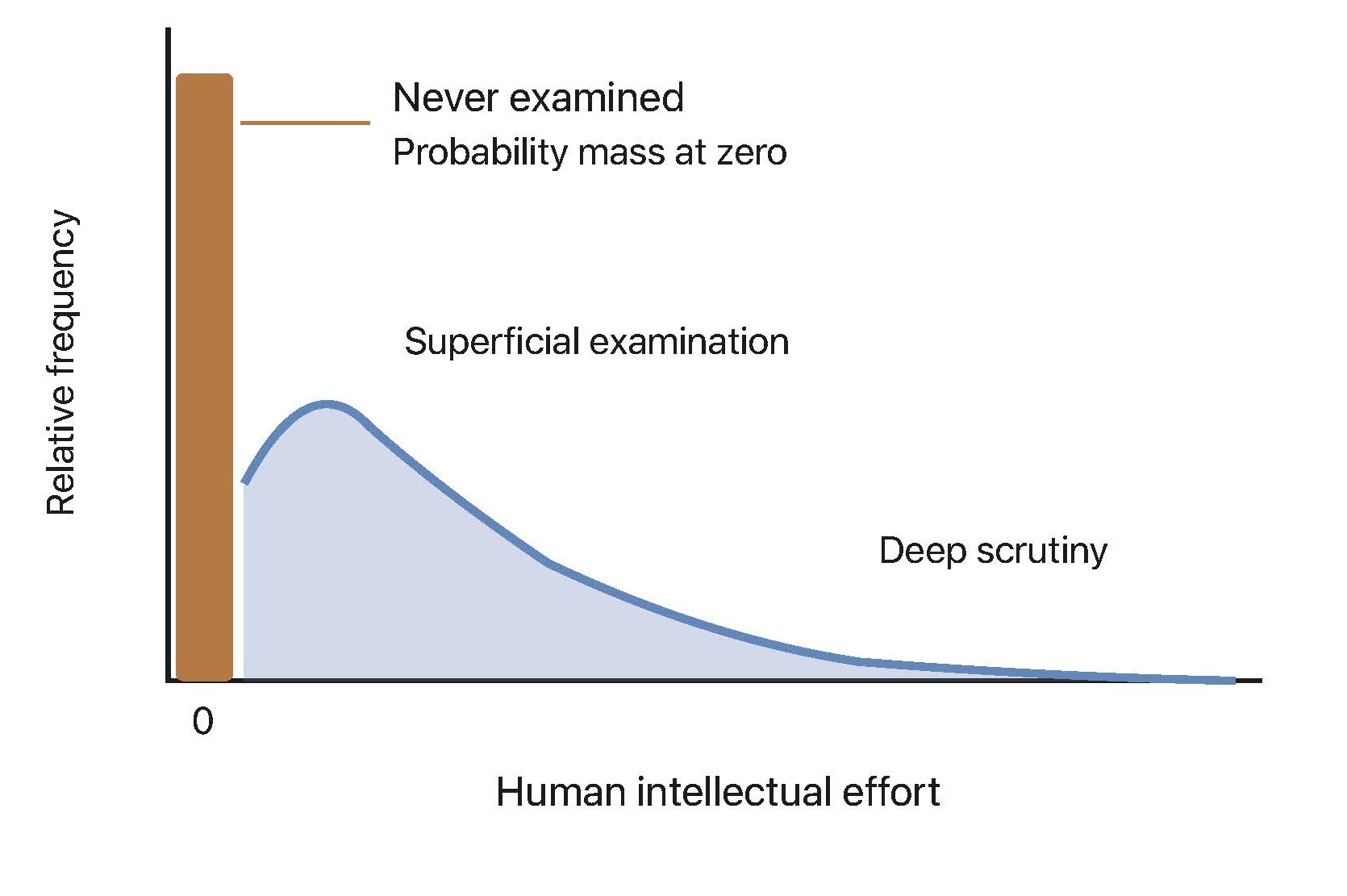}
    \caption{Distribution of Human Intellectual Effort}
    \label{fig:dist-effort}
\end{figure}
It is a unique property of AI proof generators that the cost of producing proofs is effectively zero, so we need a model that accommodates the unconstrained but predictable asymptotic growth in proof production and unpredictable but constrained capacity of human mathematicians to verify proofs. It is evident from Figure (\ref{fig:dist-effort}) that using current technology growth curves expands the mass of proofs that are never examined, but it does not rule out that there are innovative compensating checks (perhaps involving AI assistance) that sort proposed theorems into those that deserve deep scrutiny and those that do not. The difficulty is that human capacity is largely a product of human inventiveness independent of technology induced productivity improvements.\footnote{Although outside the scope of this paper, there are reasons to doubt the existence of such strategies, particularly if they rely on combinations of formal proof systems under the mistaken assumption that multiple formal---but independent---verifiers can change underlying informal inferences about states of knowledge. Suppose there is an assignment of \textit{Evidentiary Belief B} to a statement $T$ that has undergone verification by independent verifiers $V_i$, which we can denote by $V_i(T)$. But what justifies $B(T|V_1,...V_{n+1})\geq B(T|V_1,...V_n)?$ Under what conditions does repeated verification cause rational belief to approach some specified upper bound? Neither property follows from the soundness or completeness of the original formal systems.}

In any proof system with $N$ distinctly encoded proofs
at some instant $t$, the number of proofs whose binary
representations have length at most $k$ is bounded
above by $2^{k+1}-1$. Consequently, for any fixed
$0<\alpha<1$, the proportion of proofs whose
representations have length at most $\alpha\log_2 N$
is bounded above by
\begin{equation}
    \frac{2}{N^{1-\alpha}}.
\end{equation}

Assuming that an insertion or deletion of a single
character (e.g., $\neg$) can alter the validity of
the encompassing proof, an examination that omits
characters cannot, in general, distinguish proofs
of different, possibly contradictory propositions.
Under the assumption that examination requires
reading the representation at a cost proportional
to its length, all but a vanishing proportion of
proofs therefore require effort of at least
$c\alpha\log_2 N$, where $c>0$.

The observed effort is still subject to the
capacity constraint
\begin{equation}
    \sum_{i=1}^{N}\hat{h}_i \leq H(N).
\end{equation}

Since
\begin{equation}
    \mathbb{E}_N[\hat{h}]\leq\frac{H(N)}{N},
\end{equation}
the probability of successful examination of a
uniformly randomly selected proof is bounded by
\begin{equation}
    \Pr(\hat{h}_i\geq h_i)
    \leq
    \frac{2}{N^{1-\alpha}}
    +\frac{H(N)}{c\alpha N\log_2 N},
\end{equation}
by partitioning the population into short and
long representations and applying Markov's
inequality.

Therefore,
\begin{equation}
    \Pr(\hat{h}_i<h_i)
    \geq
    1-\frac{2}{N^{1-\alpha}}
    -\frac{H(N)}{c\alpha N\log_2 N}.
\end{equation}

Suppose that human assessment capacity grows
asymptotically more slowly than $N\log_2 N$.
Then
\begin{equation}
    H(N)=o(N\log_2 N)
\end{equation}
implies that
\begin{equation}
    \lim_{N\to\infty}\Pr(\hat{h}_i<h_i)=1.
\end{equation}

At first sight, it might still seem possible that a superlinear $H(N_t)$ as a function of time, might yield enough excess capacity to keep up with $N(t)$.  That is an unlikely prospect.  Sustaining a nonvanishing proportion of even adequately \textit{examined} (let alone \textit{verified}) proofs requires
\begin{equation}
    H(N_t)= \Omega(N_t\log_2 N_t),\quad t\rightarrow\infty,
\end{equation}
and there is nothing to suggest that anything more than sublinear improvement is possible.
\section{Even Correct Proofs Can Be Lemons}

As the epigraph for this paper suggests, economists have long-considered the effect on institutions of profligate production of information, but apparently have  never married the question of market failure to whether information itself is thus devalued. But Simon's Principle implies an inescapable limitation of automated proof-solving, and, in effect defines a new category of market failure in which even perfectly engineered products undermine value. In other words: AI-generated proofs do not have to be shown invalid to be rejected.

In his seminal paper on the market for lemons \cite{akerlof1970lemons}, Akerlof demonstrated that uncertainty about the quality of goods can undermine the economic institutions through which those goods are exchanged. When buyers cannot reliably distinguish high-quality goods from inferior ones, the resulting market price discourages sellers of high-quality goods from participating. The resulting deterioration in the quality of goods offered for sale can ultimately destroy the market itself. The social cost is not simply that buyers acquire inferior goods but that opportunities for otherwise productive exchanges are lost.

The automated proof-solving market exhibits a related but fundamentally different vulnerability. Whereas Akerlof's model depends on an asymmetry in the information available to buyers and sellers and the resulting behavior of market participants, the failure described here arises from a structural asymmetry between production and assessment capacity. Even if all the goods produced are of high quality, and all participants behave rationally and honestly, the capacity of the market to establish their value asymptotically vanishes as a proportion of its output. The existence of lemons is not a necessary condition for market failure.

To distinguish from Akerlof: Even a population consisting entirely of correct and intellectually valuable proofs is subject to two complementary properties. (Structural) If proof production asymptotically outpaces the growth of human intellectual capacity, the proportion of proofs receiving any fixed positive level of intellectual scrutiny converges to zero, and (Empirical) if initiating intellectual scrutiny has a non-vanishing minimum cost, the proportion of proofs receiving no human scrutiny whatsoever converges to one.

The first is independent of human behavior. The second depends on an empirically testable characteristic of human behavior, much as our ballot verification work does. Neither proposition requires assumptions about the correctness of the proofs, the soundness of Lean, the distribution of mathematical quality, or the incentives of mathematicians.

\section{The Cost of Assimilation}
Once a proof is checked, it must still be assimilated into the global mathematical knowledge base, which sounds like a straightforward process that should integrate with existing publication and distribution channels for research mathematicians without unduly burdening human review capacity. That would be true were it not for unaccounted-for verification costs and the inherently recursive nature of assimilation itself.

On November 27, 2026, a discussion group dedicated to human understanding of a 300,000-line verification of the Riemann results was active. A new, readable 76,000-line proof had been uploaded and characterized as the intuitive model for the Lean proof. Contributor David Loeffler disagreed:\footnote{\href{https://rh-polymath.zulipchat.com/\#narrow/channel/658376-Human-written-links-of-interest/topic/contributing.20to.20Lean.20proof/near/644068529}{Zulip discussion}}
\begin{quote}

I heared [sic] the 300k line version came to be by reducing the 17m line version to 76k lines, then making it readable again.
\ldots

I doubt that the 300k line proof is an "expansion" of the 76k line proof, because I found an expositional flaw in the 76k line proof that is not there in the 300k one. 

In short: there are two closely related objects in p-adic Hodge theory that play a role in the proof, Fontaine's rings $B_{\max}$ and $B_{\mathrm{cris}}$. The 300k line proof defines both (correctly). The 76k line proof defines only (the object conventionally called) $B_{\max}$ **but labels it as `BCris'**. 

Obviously this does not invalidate the proof in any way, it's just a little confusing for humans trying to read the proof and match it up with the literature. Since this mistake is not present in the 300k line proof, but is in the 76k line one, I think it very unlikely that the former was produced from the latter.

\end{quote}
Although he does not invalidate the proof, Loeffler clearly questions the claim that the longer proof was produced by making the shorter proof more readable---and parenthetically that the shorter proof could mislead a mathematician trying to understand the argument by consulting the published mathematical literature. 

The difficulty Loeffler uncovered is that an uninitiated reader must understand Lean code to understand the simpler proof. ``BCris" is a name assigned to a mathematical object within the Lean code.

A mathematician familiar with the relevant literature would naturally assume that it denotes Fontaine's ring \(B_{\mathrm{cris}}\). Fontaine's rings are mathematical structures developed by the French mathematician Jean-Marc Fontaine to connect two different ways of describing the same underlying mathematical structure. The two rings Loeffler refers to are the crystalline period ring $B_{\mathrm{cris}}$ and a larger, related ring that is often easier to work with called $B_{\max}$. They are not interchangeable. In fact, beginning with the field $\mathbb Q_p$,
\begin{equation} \label{eq:p-adic}
\mathbb Q_p\subsetneq B_{\mathrm{cris}}
\subsetneq B_{\max}\subsetneq B_{\mathrm{dR}}.
\end{equation}

\noindent where $B_{\mathrm{dR}}$ is the De Rham period ring, which contains both.\footnote{Nonspecialists are directed to Brinon and Conrad's 2009 CMI Summer School notes available at \href{https://math.stanford.edu/~conrad/papers/notes.pdf}{Stanford lecture notes}.} In the shorter proof, however, the conventional name for the former is assigned to the latter. Although the two rings give rise to the same notion of admissibility, they are distinct mathematical objects. The reader is therefore confronted with an established mathematical name whose referent has changed. 

Lean does not care what the object is called.  It simply checks the logical consequences of its definition, not whether its name faithfully communicates its intended mathematical meaning.  Three levels of understanding are at work in this example:
\begin{description}
    \item[Lean:] The verification software knows the formal definition associated with BCris.
    \item[Specialist:]Someone working on the RH proof might plausibly recognize that the definition does not correspond to the conventional mathematical meaning of the name.
    \item[Non-specialist:] An ordinary working mathematician---a graduate student, for instance---has no obvious way of discovering the discrepancy without acquiring Specialists' knowledge.  In short, a reader must independently verify the correspondence between the formal vocabulary and the established mathematical vocabulary.  Lean certification does not assure that correspondence. 
\end{description}

In conventional mathematics, $B_{\mathrm{cris}}$ is a node in a large, historically cumulative network of definitions, theorems, conjectures, examples, and narrative descriptions of intuitive concepts.  A mathematician who encounters $B_{\mathrm{cris}}$ invokes that network. The shorter Lean proof silently establishes a different network around the same name.  Both networks are internally consistent, but they are not semantically equivalent.

The divergent networks are invisible to the proof-checker, and because subsequent proofs can inherit and build on the altered vocabulary, a knowledgeable reader may import established mathematical intuitions that are not warranted by the formal definition.  Reconciliation requires external knowledge.  Thus, a mathematician who reads an entire formal proof may not be able to establish its relationship to existing mathematical knowledge.

Loeffler has identified one such divergence, but we have no basis for estimating how many others exist in the proof.

\section{Recursive Implications for Proof-Solving}
Automated proof production can thus silently introduce internally consistent but increasingly divergent mathematical knowledge bases, like those represented in Equation \ref{eq:p-adic} above. In conventional mathematical reasoning, introducing a different definition is generally a deliberate intellectual act. With Lean, it can happen quietly as a byproduct of proof generation or compression. 

Within a Lean proof, references are unambiguous, but across the boundary between the formal proof and established mathematics, references can be opaque.  Therefore, if $h_i$ represents the human effort required to examine proof $i$, and $s_i$ is the additional effort required to reconcile its semantic network with existing mathematical knowledge, the capacity constraint of Equation \ref{eq:capacity} becomes:
\begin{equation}
 \sum_{i=1}^{N} (h_i+s_i) \leq H   
\end{equation}
Note there is no established reason to believe that $S_i$ is bounded by any practically meaningful function of proof length.  Indeed, proof compression might reduce $\hat h_i$ and increase $s_i$.

Not only is the intellectual burden imposed by a proof not necessarily contained within the proof itself, but its examination can also propagate recursively by virtue of side agreements and local definitions in proofs of propositions on which the current proof depends.  Each of those proofs, in turn, has its own dependencies, so the obligation to reconcile recurs.

Let $D^*(P)$ represent the transitive closure of the mathematical dependencies of $P$ and let $s(Q)$ represent the cost of reconciling the local semantic network of proposition $Q$ with existing mathematical knowledge.  If reconciliation tasks are independent and non-overlapping, then the additional burden is at least
\begin{equation}
S(P) \geq \sum_{Q \in D^*(P)} (h_i+s_i).    
\end{equation}
However, independence is itself a simplifying assumption. In practice, reconciliation may require establishing relationships between dependencies, and resolving the resulting incompatibilities may generate entirely new mathematical questions.  
\section{Conclusion}

Under modest assumptions, automated proof production may consume human intellectual capacity, even if capacity increases superlinearly, faster than it can be examined. Furthermore, automated proof production can erode the accumulated semantic agreements that make examination tractable in the first place. What erodes is the mathematician's warranted ability to invoke them in new contexts. Knowledge becomes fragmented across potentially divergent semantic networks.

This suggests a particularly troubling dynamic. As the population of formally verified proofs grows, the amount of mathematical knowledge that can be confidently brought to bear on any particular proof could actually decrease.
\section{Acknowledgement}
I am indebted to Jon Lindsay for pointing me to Askerlof's fundamenal work.
\bibliographystyle{plain}
\bibliography{main}
\end{document}